\documentclass[letterpaper]{article} 
\usepackage[preprint]{aaai2027} 
\usepackage[hyphens]{url} 
\usepackage{graphicx} 
\usepackage{natbib} 
\usepackage{caption} 
\usepackage{booktabs}
\usepackage{amssymb}
\usepackage{amsmath}
\title{GroundedPPT: From Slide Images to Editable PowerPoint via Relation-Aware Reconstruction and Render-Guided Local Refinement}
\author{Kun Zhou, Xinran Jin, Wenmian Yang, Zhensheng Wang, Weijia Jia}
\affiliations{}

\begin{document}

\maketitle

\begin{abstract}
Recovering an editable PowerPoint slide from a raster image is not merely a problem of pixel-level reproduction. A page-sized image can closely match the reference but provides no editable structure, whereas reconstructing every visual region as an independent primitive can disrupt the original layout and object relationships. The central challenge is therefore to determine an appropriate representation for each region and refine the reconstruction without damaging content that is already accurate. To address this challenge, we introduce GroundedPPT, a two-stage framework for relation-aware reconstruction and render-guided local refinement. GroundedPPT first recovers text, native shapes, connectors, and necessary local images, and organizes them using a containment hierarchy, connector attachments, and layer-order constraints to construct an initial PPTX. It then renders the slide in Microsoft PowerPoint, uses object-hidden renderings as influence evidence to restrict repairs to candidate slide objects, and applies localized repairs subject to target-region improvement and non-target preservation. We further introduce GroundedPPT-Bench, a benchmark of 300 slides from 154 presentations that evaluates rendered fidelity, native-content recovery, and unnecessary image substitution within a unified protocol. On GroundedPPT-Bench, GroundedPPT outperforms the evaluated reconstruction systems in both rendered fidelity and native-content recovery, attaining an LPIPS of 0.1452 while limiting excess image coverage to 2.59\%. These results indicate that visually faithful reconstruction can be combined with partial recovery of supported native PowerPoint primitives without relying on page-level image substitution.
\end{abstract}

\section{Introduction}

\begin{figure}[t]
\centering
\includegraphics[width=\columnwidth]{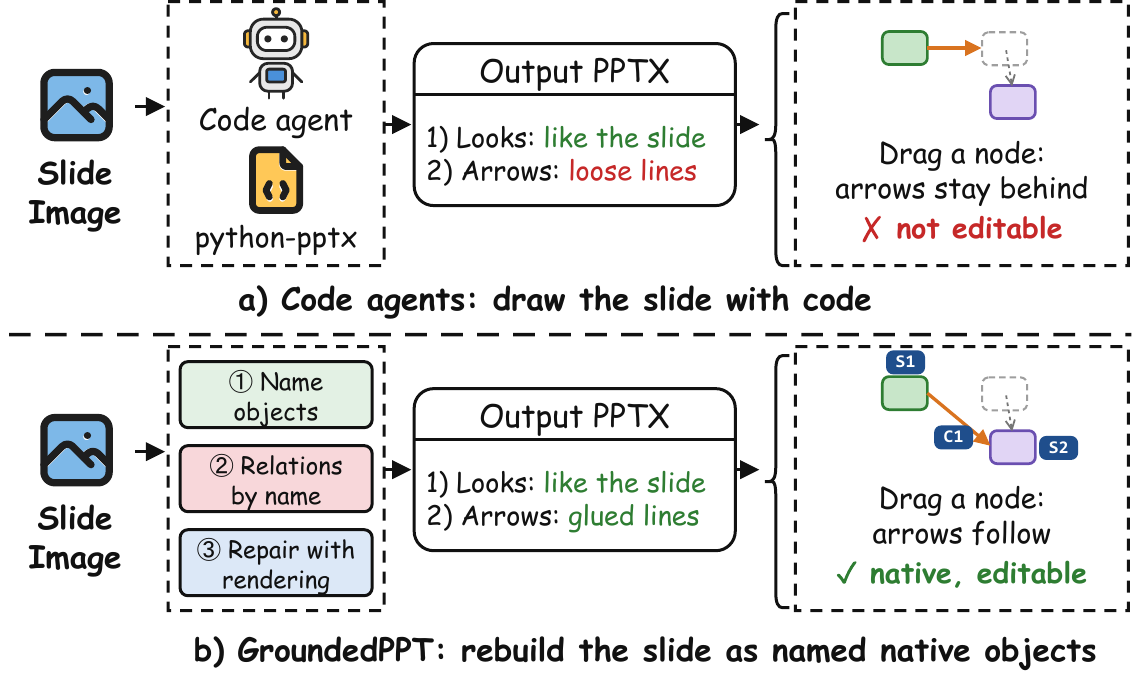}
\caption{Both the code agent (a) and GroundedPPT (b) reconstruct the slide visually.}
\label{fig:teaser}
\end{figure}

Presentation slides are widely used in business reporting, education, and scientific communication \cite{fu2022doc2ppt,ge2025autopresent,zheng-etal-2025-pptagent,zhou-etal-2026-automatic}. Although slides are originally created as editable PowerPoint files, they are often distributed only as screenshots, image previews, or flattened PDFs. Reusing such content requires manually recovering its text, graphics, and layout, which is time-consuming for slides containing many cards, process nodes, icons, and connectors \cite{tang-etal-2025-slidecoder,gonzalez2026dead}. This motivates reconstructing a PowerPoint slide with independently addressable native elements from a single raster image.

A central difficulty of this task is that visual similarity does not imply useful reconstruction \cite{liu2026designascode}. Inserting the reference image as a page-sized picture can reproduce its appearance almost perfectly, but recovers no independently addressable text, shapes, or connectors \cite{chen2025accordion,qu2025igd}. Conversely, forcing every visible region into drawing primitives may fragment complex graphics and reduce visual fidelity \cite{ma2022live,hazimeh2026semantic}. A useful reconstruction should therefore preserve the rendered appearance, recover supported content as native PowerPoint elements, and avoid unnecessary image substitution.

Recent multimodal models and code agents have enabled structured slide reconstruction from reference images \cite{tang-etal-2025-slidecoder,gonzalez2026dead,hazimeh2026semantic}. Render-guided methods further improve generated content by inspecting its intermediate visual output \cite{liang2026render,deng2026visrefiner,zheng-etal-2026-deeppresenter}. However, two challenges remain. First, a system must determine whether each visual region should be represented as text, a native shape, a connector, or a local image, and organize the recovered elements according to their visual relations. Treating all elements jointly can produce duplicated text, fragmented graphics, unattached connectors, and incorrect occlusion. Second, a discrepancy in the rendered slide does not directly identify which generated object should be modified. Unrestricted revision may correct one region while damaging content that is already accurate.

To address these challenges, we propose GroundedPPT, a two-stage framework that connects relation-aware reconstruction with render-guided local refinement. GroundedPPT first recovers text, native shapes, connectors, and local images in separate steps. It then organizes these elements using a containment hierarchy, connector attachments, and layer-order constraints and compiles them into an initial PPTX. This representation does not attempt to reproduce the exact source object tree, which may not be uniquely determined from the image. Instead, it seeks a visually faithful composition of well-defined native elements and necessary local images.

GroundedPPT subsequently renders the generated PPTX using Microsoft PowerPoint and compares it with the reference image. Using persistent identifiers and recovered relations, it selects candidate objects for each discrepancy region; when several objects are plausible, object-hidden renderings show which ones affect the region and help localize the repair. Each proposed repair is re-rendered and retained only if it improves the target region while preserving the rest of the slide and keeping the PPTX valid; otherwise, the preceding slide state is restored. This validation limits unintended changes outside the repaired region.

To support systematic evaluation, we introduce GroundedPPT-Bench, containing 300 slide images and their source PPTX files from 154 presentations. The benchmark jointly evaluates rendered fidelity, native text and object recovery, connector recovery, and unnecessary image substitution. Experiments against general-purpose code agents and existing slide-reconstruction systems show that GroundedPPT outperforms all external baselines on the six reported visual-fidelity and native-content metrics, demonstrating that improved appearance can be achieved together with stronger native-content recovery. Ablation studies indicate that typed element recovery improves visual fidelity and text recovery, whereas relation modeling provides complementary gains in layout, shape, and connector recovery. Render-guided refinement further improves visual fidelity, while validation and rollback substantially reduce unintended changes outside the repaired regions.

Our contributions are summarized as follows:
\begin{itemize}
    \item We introduce GroundedPPT-Bench, a benchmark of 300 slide image--PPTX pairs for evaluating both rendered fidelity and native PowerPoint content instead of treating visual similarity as a complete measure of reconstruction quality.
    \item We propose GroundedPPT, which separately recovers text, native shapes, connectors, and local images and organizes them through a factorized relation representation comprising a containment hierarchy, connector attachments, and layer-order constraints.
    \item We develop a render-guided local refinement procedure that restricts repairs using persistent object correspondence and rendered influence evidence, with target/non-target validation and rollback to reduce unintended changes.
\end{itemize}

\section{Related Work}

\subsection{Slide Generation and Reconstruction}
Automatic slide authoring has progressed from selecting and arranging document content \cite{wang2017phrase,sun-etal-2021-d2s,fu2022doc2ppt} to multimodal systems that generate layouts or update existing decks from instructions and templates \cite{ge2025autopresent,zheng-etal-2025-pptagent,zhou-etal-2026-automatic,zeng2026slidetailor}. These methods assume access to source documents, instructions, or editable objects. In contrast, our task recovers native PowerPoint content from only a rasterized slide. More directly, SlideCoder generates \texttt{python-pptx} programs from reference designs, Images2Slides recreates detected regions through the Google Slides API, and SliDer derenders slide images into editable SVGs \cite{tang-etal-2025-slidecoder,gonzalez2026dead,hazimeh2026semantic}. They establish the feasibility of editable image-to-slide reconstruction, but do not jointly address PowerPoint representation selection, inter-object relations, and object-local refinement. Moreover, SliDer produces SVG rather than native PPTX content and is therefore not directly comparable under PowerPoint-specific shape and connector metrics. GroundedPPT instead reconstructs supported native PowerPoint primitives together with their relations and maintains their identities during refinement.

\subsection{Structured Reconstruction and Render-Guided Refinement}
Document-understanding models recover text and layout semantics \cite{kim2022donut,huang2022layoutlmv3}, while screenshot-to-code methods reconstruct executable interfaces \cite{si-etal-2025-design2code}. Raster-vectorization and layered-design methods further recover editable paths, primitives, or design layers \cite{li2020diffvg,ma2022live,rodriguez2025starvector,chen2025accordion,qu2025igd,liu2026designascode}. However, these representations do not directly capture native PowerPoint objects or their containment, connector-endpoint, and layer-order relations. Execution-aware and render-guided methods improve programs, graphics, interfaces, and presentations by inspecting their outputs \cite{madaan2023selfrefine,chen2024selfdebug,liang2026render,deng2026visrefiner,zheng-etal-2026-deeppresenter}. Such methods may make broad revisions, while visual discrepancies alone do not identify which objects to modify; final-render similarity does not measure native-object recovery. GroundedPPT uses persistent object correspondence and rendered influence to restrict repairs, retaining updates only after target-region, non-target-region, and file-validity checks.

\section{GroundedPPT-Bench}
\label{sec:benchmark}

\subsection{Task Definition}
GroundedPPT-Bench evaluates the reconstruction of a PowerPoint slide from a single raster image. A method receives only the reference image and generates a valid PPTX, while the source PPTX is used only for evaluation. In this work, editability is operationalized as the recovery of visible content into independently addressable native text, supported PowerPoint shapes, and connectors; we do not require recovery of unsupported object types or the exact source authoring structure. The benchmark therefore evaluates rendered appearance, visible-text accuracy, supported native-object localization and recovery, and unnecessary image substitution.


\subsection{Data Collection and Selection}

We collected 253 editable presentations from publicly available PresentationGO templates,\footnote{\url{https://www.presentationgo.com/}} containing 764 slides. We removed files that could not be reliably opened or rendered, as well as blank pages, advertisements, copyright notices, and pages containing little editable content. This filtering produced 439 eligible slides.

We then prioritized slides with richer editable structures according to their text, shape, connector, and image content, while limiting the number of selected pages from each presentation. The resulting benchmark contains 300 slides from 154 presentations, covering timelines, process diagrams, comparison layouts, text-intensive pages, and infographics. Each selected page is stored as an independent one-slide PPTX and rendered as its reference image. The complete filtering criteria and selection procedure are provided in Appendix A of the supplementary material.

\subsection{Information Used for Evaluation}

For each slide, we extract visible text, native shapes, connectors, and image regions from the source PPTX as evaluation references. Grouped objects are mapped to slide-level coordinates, and text contained in shapes is evaluated separately from the graphical object. These references support evaluation of visible content without requiring identical internal object structures.

On average, each slide contains approximately 16 text elements and 21 editable shapes. Among the 300 slides, 83 contain native connectors and 207 contain image objects, covering both primarily vector-based pages and pages that combine editable elements with legitimate visual assets. Detailed dataset statistics are provided in Appendix A of the supplementary material.

Because redistribution terms vary across the original templates, we do not redistribute the source PPTX files directly. Instead, we release the source links, collection dates, original page numbers, selection records, and collection and evaluation code, enabling the benchmark to be reconstructed and audited from the original sources.

\section{GroundedPPT}
\label{sec:method}

\subsection{Overview}

\begin{figure*}[t]
\centering
\includegraphics[width=\textwidth,height=0.40\textheight,keepaspectratio]{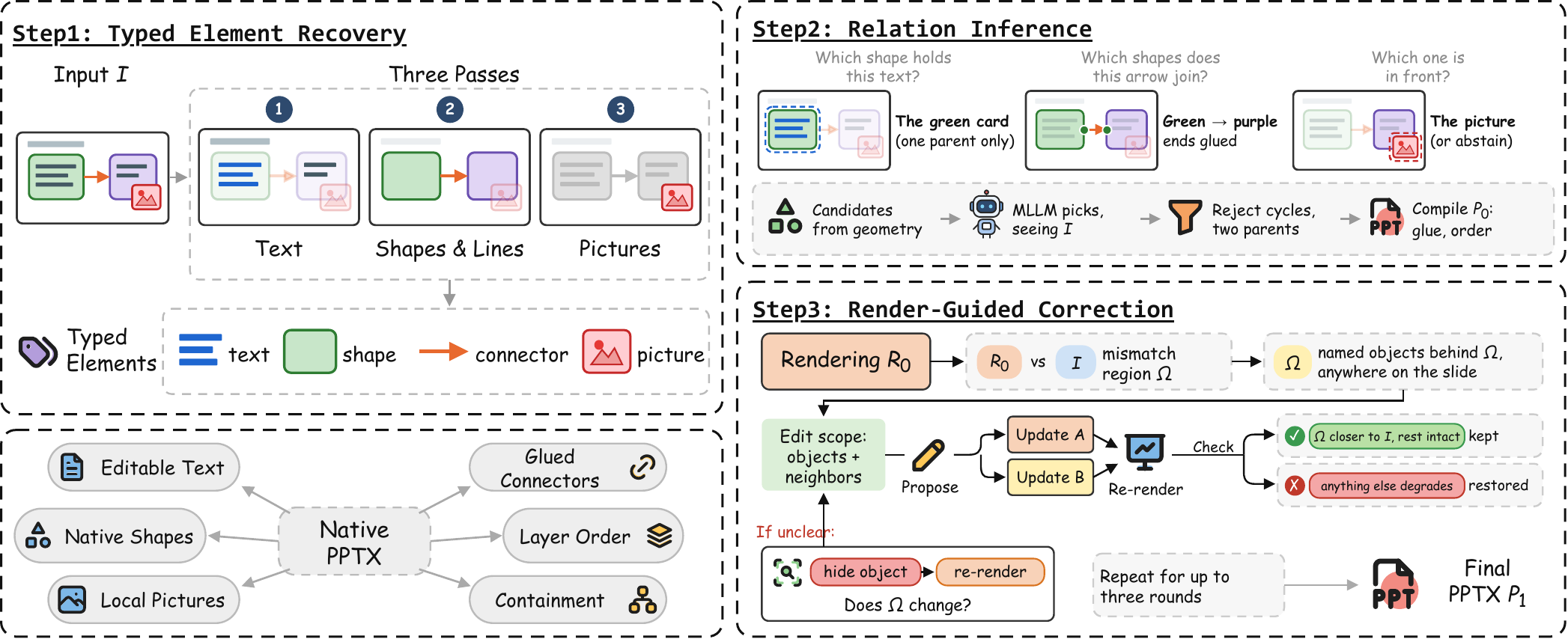}
\caption{GroundedPPT first reconstructs typed slide elements and their relations, and then refines the resulting PowerPoint file through render-guided object-local repair.}
\label{fig:framework}
\end{figure*}

As illustrated in Figure~\ref{fig:framework}, GroundedPPT consists of two stages: relation-aware reconstruction and render-guided local refinement. Given a reference slide image \(I\), the first stage sequentially recovers text, native shapes, connectors, and local images. It then infers a containment hierarchy, connector attachments, and layer-order constraints among the recovered elements and compiles them into an initial PPTX \(P_0\). The second stage, termed Grounded Refinement, renders \(P_0\) using Microsoft PowerPoint, grounds visual discrepancies to persistent slide objects, and retains object-local repairs only after render-based verification, producing the final PPTX \(P_1\).

GroundedPPT maintains a structured slide state throughout this process. Each recovered element is assigned a persistent identifier together with its geometry and type-specific properties, and the compiler preserves its correspondence with the generated PowerPoint object. Combined with the recovered relations, this correspondence allows the refinement stage to locate and modify candidate objects associated with a discrepancy without regenerating the complete slide.

\subsection{Typed Element Recovery}
\label{sec:element-reconstruction}

A slide image does not reveal whether a visual region should be represented as text, a native shape, a connector, or a local image. Recovering all regions jointly can therefore produce duplicated text, unsuitable shapes, unattached connectors, and unnecessary image substitution. GroundedPPT instead recovers the four element types in a fixed sequence, allowing each step to use the content recovered previously.

\paragraph{Text recovery and suppression.}
Text frequently appears over cards, arrows, and other graphical elements. GroundedPPT therefore recovers text first, both to preserve it as independently editable text boxes and to identify character regions that may interfere with subsequent shape recovery. Given the reference image \(I\), a multimodal model identifies editable text elements and returns their content, bounding boxes, and formatting properties. Text embedded in a logo, screenshot, or illustration is excluded from independent text recovery and retained later within the corresponding local image, preventing the same visual content from being represented twice. 

GroundedPPT subsequently constructs a text-suppressed auxiliary image \(I_{\mathrm{ts}}\) to expose graphical boundaries obscured by character strokes. Rather than masking complete text boxes, which may remove the fill or outline of an underlying shape, it masks only individual text-line regions and fills them using background colors estimated from neighboring pixels. Because suppression may also remove useful visual information, \(I_{\mathrm{ts}}\) is used only as an auxiliary input together with \(I\). The former exposes the underlying graphical structure, while the latter preserves the complete visual evidence. 

\paragraph{Native-shape and connector recovery.}
GroundedPPT next reconstructs graphical content that can be represented as native PowerPoint objects. The multimodal model jointly examines \(I\) and \(I_{\mathrm{ts}}\) under a prompt specifying the supported PowerPoint object types. It recovers suitable graphical regions as native shapes with their geometry, fills, and outlines, and represents visible lines and arrows as editable connectors with their paths, endpoint positions, and appearance. Connectors remain independent objects at this stage because a visible line may function either as a structural connection or as a decorative element. Their attachments to other slide objects are determined during relation modeling. 

\paragraph{Local-image recovery.}
After recovering text, native shapes, and connectors, GroundedPPT constructs a coverage-aware auxiliary image \(I_{\mathrm{cov}}\) that marks the represented regions and highlights the remaining visual content. A multimodal model jointly examines \(I\) and \(I_{\mathrm{cov}}\) to identify logos, photographs, detailed icons, textures, and illustrations that cannot be represented adequately using the supported native objects. For each selected region, it returns a tight bounding box and determines whether the image should appear independently or be layered over a native shape. GroundedPPT extracts only this region from \(I\) rather than inserting the complete slide as a picture. For example, when a detailed icon appears inside a simple badge, the badge remains an editable native shape while only the icon is retained as a local image. Further details on typed element recovery, including auxiliary-image construction, supported object types, prompts, and output schemas, are provided in Appendix B of the supplementary material.

Before relation modeling, GroundedPPT discards records with invalid identifiers, unsupported types, or invalid geometry and removes clear duplicate representations. Spatial overlap alone is not treated as duplication because text inside a shape and a local image layered over an editable background are valid compositions. A record is removed only when its visible content is already represented by another recovered element, such as text duplicated within a logo crop. The remaining text, shape, connector, and local-image records, together with their persistent identifiers, form the typed element set \(\mathcal{E}\) used for relation modeling.

\subsection{Relation Modeling}
\label{sec:relation-construction}

Typed element recovery produces a set of independently editable objects but does not specify how they form a coherent slide. It cannot determine whether a text box belongs to a card, whether a connector links two process nodes, or which object should appear in front when elements overlap. These relations cannot be inferred reliably from geometry alone because spatial proximity or overlap does not necessarily indicate containment, attachment, or occlusion. GroundedPPT therefore factorizes the relations among the recovered elements into a containment hierarchy \(\mathcal{H}\), connector attachments \(\mathcal{A}\), and layer-order constraints \(\mathcal{Z}\).

\paragraph{Object-index representation.}
To associate visual relations with specific PowerPoint objects, GroundedPPT constructs a separate object-index image for each relation type. Each image places the relevant recovered elements at their predicted locations and labels them with persistent identifiers, such as \texttt{T01}, \texttt{S01}, and \texttt{C01} for a text box, native shape, and connector. The multimodal model jointly examines the reference image and the corresponding object-index image. The reference preserves the original visual evidence, while the object-index image identifies the recovered objects involved in that evidence. The model can therefore return explicit relation records using persistent identifiers without placing annotations directly over the reference image. Further details on object-index construction, relation inference, and relation validation are provided in Appendix B of the supplementary material.

\paragraph{Containment hierarchy.}
Slides are commonly organized as nested visual units rather than flat collections of objects. GroundedPPT represents this organization as a hierarchy \(\mathcal{H}\) rooted at the slide, in which native shapes may serve as containers or as children of larger shapes, while text and local images normally form leaf nodes. The hierarchy records only direct containment. For example, if a card contains a title and an icon badge, and the badge contains a local icon, the icon is assigned directly to the badge rather than redundantly to both the badge and the outer card.

To recover the hierarchy, the multimodal model receives the reference image, a containment object-index image, and the candidate parent shapes for each element. It returns the identifier of the immediate parent or the slide root when no local container is supported by the visual evidence. GroundedPPT discards invalid assignments and ensures that each element has at most one immediate parent and that the resulting hierarchy contains no cycles.

\paragraph{Connector attachments.}
The containment hierarchy organizes elements into local visual units, whereas connector attachments \(\mathcal{A}\) record how these units are linked. The preceding recovery stage has already identified each connector's visible path, direction, endpoint positions, and appearance. Relation modeling therefore determines whether the connector is attached to slide objects and, if so, which native shapes correspond to its start and end.

For each connector, the multimodal model receives the reference image and a connector-attachment object-index image containing the connector and its candidate endpoint shapes. It returns a structured record containing the connector identifier and the identifiers of its start and end shapes. If the visible line functions only as a divider or decoration, or if either endpoint cannot be associated reliably with a shape, GroundedPPT creates no attachment relation and retains the line as an independent editable object. For a confirmed relation, the compiler attaches the connector endpoints to the selected shapes when constructing the PPTX.

\paragraph{Layer-order constraints.}
Containment and connector attachments do not determine how overlapping elements should be stacked. GroundedPPT therefore represents local layer order using pairwise front--back constraints \(\mathcal{Z}\). It first uses the recovered bounding boxes to identify object pairs whose visible regions intersect and then provides these pairs to the multimodal model together with the reference image and a layer-order object-index image. For each pair supported by visible occlusion evidence, the model returns the identifiers of the front and back objects. When the reference provides insufficient evidence, no additional layer-order constraint is introduced.

Finally, GroundedPPT applies the recovered containment assignments, connector attachments, and layer-order constraints to the typed element records and compiles them into the initial PPTX \(P_0\). The compiler preserves the correspondence between each persistent identifier and its generated PowerPoint object, allowing the refinement stage to locate and modify objects associated with diagnosed discrepancies without reconstructing the complete slide.

\subsection{Render-Guided Local Refinement}
\label{sec:local-refinement}

The initial PPTX \(P_0\) may still differ from the reference image \(I\) because of text wrapping, inaccurate geometry, connector placement, or layer order. Regenerating the complete slide may correct these discrepancies but can also disturb regions that are already accurate. GroundedPPT therefore applies Grounded Refinement, a render-guided local refinement module that grounds diagnosed discrepancies to persistent slide objects and retains object-local repairs only after verifying their rendered effects.

\paragraph{Discrepancy diagnosis and candidate selection.}
GroundedPPT compares the rendering \(R_0\) of the initial PPTX with \(I\), using an auxiliary view in which each slide object is labeled with its persistent identifier. The diagnosis identifies a fixed target region, discrepancy type, and intended correction for each detected error. The supported types include incorrect text layout, inaccurate object geometry, missing or duplicated elements, misaligned connectors, and incorrect layer order. The target regions remain unchanged during subsequent candidate selection, repair, and validation.

For each discrepancy, GroundedPPT first selects objects that overlap its target region and then includes directly related objects according to the containment hierarchy, connector attachments, and layer-order constraints. When several objects may influence the same region, GroundedPPT temporarily hides each candidate and re-renders the initial slide. A visible change within the target region shows that the hidden object affects its rendering. GroundedPPT uses this evidence together with the reference and object-index images to narrow the set of objects that may be modified.

\paragraph{Object-local repair.}
For each discrepancy, the repair module receives the selected objects, their type-specific properties, the relevant relations, and, when attribution is ambiguous, the rendered influence evidence. It generates a restricted update indexed by persistent object identifiers. The update may modify text formatting, object geometry or appearance, connector placement, or local layer order. It may also remove a duplicated object or add a missing object with a new persistent identifier within the target region. Existing-object modifications are restricted to the selected objects, while directly related objects may be included only when the repair concerns a containment, connector-attachment, or layer-order relation. Repairs with overlapping target regions are processed separately, whereas repairs over disjoint regions may be grouped. 

\paragraph{Validation and rollback.}
After each proposed repair, Grounded Refinement renders the candidate PPTX using Microsoft PowerPoint and evaluates its effect within and outside the diagnosed region. A candidate is accepted only if its fixed target region becomes more similar to the reference image, content outside the target region does not deteriorate beyond a predefined tolerance, the PPTX remains valid and renderable, and unrelated native text, shapes, and connectors are neither removed nor replaced with images. A candidate that fails any condition is discarded, leaving the current slide state unchanged; otherwise, it becomes the accepted state for subsequent updates. After all proposed updates have been evaluated, the last accepted state is returned as the final PPTX \(P_1\). GroundedPPT performs no additional discrepancy-diagnosis pass. Further details on discrepancy diagnosis, object attribution,prompts, and render-based validation are provided in Appendix B of the supplementary material.

\begin{table*}[!t]
\centering
\small
\renewcommand{\arraystretch}{1.05}
\begin{tabular*}{\textwidth}{@{\extracolsep{\fill}}lcccccccc@{}}
\toprule
& \multicolumn{1}{c}{Validity}
& \multicolumn{2}{c}{Visual Fidelity}
& \multicolumn{4}{c}{Native Content Recovery}
& \multicolumn{1}{c}{Image Use} \\
\cmidrule(lr){2-2}
\cmidrule(lr){3-4}
\cmidrule(lr){5-8}
\cmidrule(lr){9-9}
Method
& \shortstack{Exec. (\%)\\$\uparrow$}
& \shortstack{SSIM\\$\uparrow$}
& \shortstack{LPIPS\\$\downarrow$}
& \shortstack{Content\\CER $\downarrow$}
& \shortstack{Layout\\mIoU $\uparrow$}
& \shortstack{Shape\\F1 $\uparrow$}
& \shortstack{Conn.\\F1 $\uparrow$}
& \shortstack{Excess Img.\\Cov. $\downarrow$} \\
\midrule
Source PPTX (Oracle)
& 100.0
& 1.0000
& 0.0000
& 0.0000
& 1.0000
& 1.0000
& 1.0000
& 0.0000 \\
Image-only Copy
& 100.0
& 0.9999
& 0.0001
& 1.0000
& 0.0002
& 0.0000
& 0.0000
& 0.9770 \\
\midrule
GPT-5.5 + Codex
& 98.7
& 0.7013
& \underline{0.3721}
& 0.0393
& 0.2504
& 0.3390
& 0.0942
& \textbf{0.0043} \\
GPT-5.5 + OpenCode
& 99.0
& 0.6948
& 0.3746
& 0.0416
& \underline{0.2605}
& \underline{0.3644}
& \underline{0.1176}
& 0.0177 \\
GPT-5.5 + DeepCode
& 100.0
& 0.6769
& 0.5090
& 0.9450
& 0.0859
& 0.0398
& 0.0405
& 0.3595 \\
GPT-5.5 + Claude Code
& 100.0
& \underline{0.7042}
& 0.3726
& 0.0571
& 0.2515
& 0.3543
& 0.1109
& 0.0282 \\
\midrule
SlideCoder
& 95.3
& 0.6308
& 0.4783
& 0.0439
& 0.1756
& 0.1965
& 0.0576
& \underline{0.0131} \\
Images2Slides
& 92.7
& 0.5521
& 0.3807
& \underline{0.0321}
& 0.2170
& 0.0000
& 0.0000
& 0.3071 \\
\midrule
GroundedPPT
& 100.0
& \textbf{0.8381}
& \textbf{0.1452}
& \textbf{0.0150}
& \textbf{0.5089}
& \textbf{0.6688}
& \textbf{0.3943}
& 0.0259 \\
\bottomrule
\end{tabular*}

\caption{End-to-end reconstruction results on GroundedPPT-Bench.}
\label{tab:main-results}
\end{table*}

\section{Experiments}
\label{sec:experiments}
\subsection{Experimental Setup}

\paragraph{Data and baselines.} We compare GroundedPPT with four GPT-5.5-based code-agent systems---Codex, OpenCode, DeepCode, and Claude Code---under the same input images and reconstruction instruction while retaining their native system prompts and tool orchestration. We also evaluate the released implementations of SlideCoder \cite{tang-etal-2025-slidecoder} and Images2Slides \cite{gonzalez2026dead}. Source PPTX and \emph{Image-only Copy} serve as unranked oracle and degenerate references, respectively. All outputs are opened and rendered using the same Microsoft PowerPoint and font environment. Further configurations are provided in Appendices A and D.

\paragraph{Evaluation metrics.} We evaluate GroundedPPT along four dimensions: file validity, visual fidelity, native-content recovery, and image substitution. Following prior slide-reconstruction evaluations \cite{tang-etal-2025-slidecoder}, \emph{PowerPoint Execution Rate} measures the proportion of generated files that can be opened and rendered. SSIM \cite{wang2004ssim} and LPIPS \cite{zhang2018lpips} compare the PowerPoint rendering with the reference image. Following prior text- and layout-based evaluations \cite{fu2022doc2ppt,gonzalez2026dead}, \emph{Content CER} measures the character error rate of reconstructed native text, while \emph{Layout mIoU} evaluates the localization of text, shapes, connectors, and image objects, accounting for missing and additional elements. We further define \emph{Shape F1} and \emph{Connector F1} to assess native-object recovery through type-constrained one-to-one matching. Because rendered similarity cannot reveal whether native content has been replaced by images \cite{hazimeh2026semantic,zhu2026structural}, \emph{Excess Image Coverage} measures the slide area covered by generated image objects outside regions corresponding to image objects in the source PPTX.

\paragraph{Implementation details.} GroundedPPT uses GPT-5.5 with \(1280\times720\) input images. All slides use identical model settings and refinement procedures; further details are provided in Appendix D.

\subsection{End-to-End Reconstruction Performance}
\label{sec:main-results}

Table~\ref{tab:main-results} yields two main observations. First, GroundedPPT achieves the strongest joint performance in rendered fidelity and native-content recovery. Compared with the best external baseline on each metric, GroundedPPT improves SSIM by 19.0\% and reduces LPIPS by 61.0\%. It also reduces Content CER by 53.3\% and raises Layout mIoU, Shape F1, and Connector F1 by 24.84, 30.44, and 27.67 percentage points, respectively. These consistent gains demonstrate that GroundedPPT improves visual fidelity together with native-content recovery rather than reproducing appearance at the expense of editability.

\begin{figure*}[t]
\centering
\includegraphics[width=0.95\textwidth]{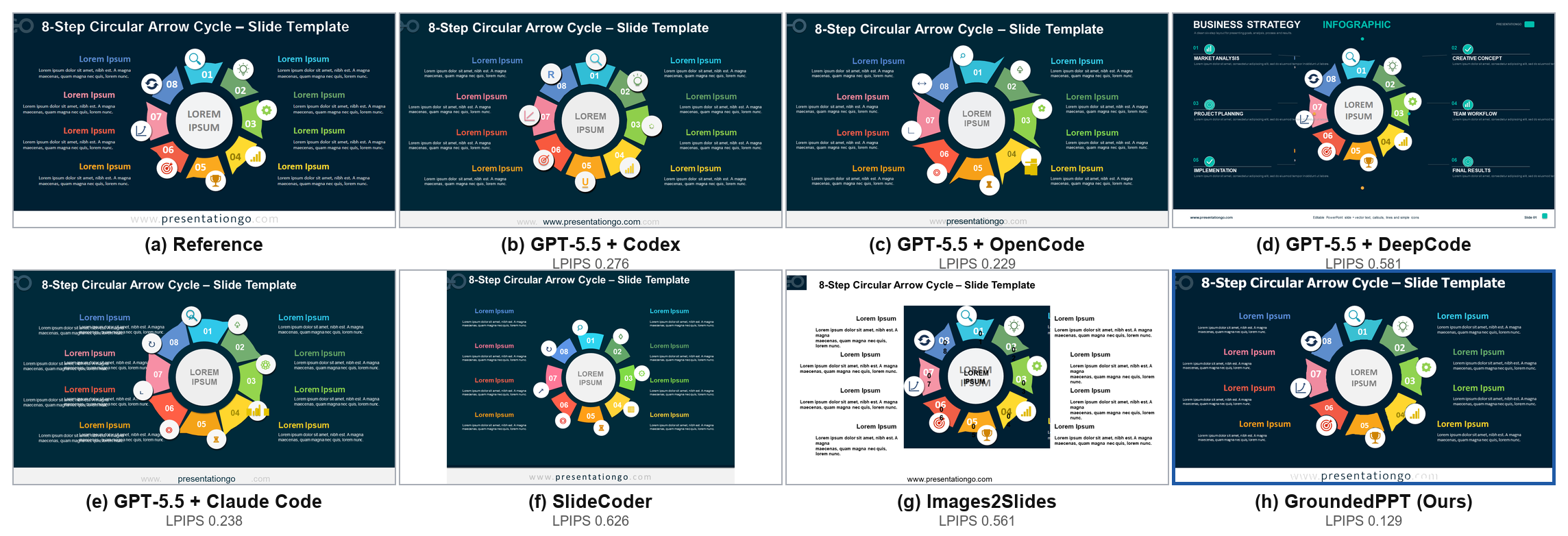}
\caption{Qualitative comparison on a representative slide.}
\label{fig:qualitative-comparison}
\end{figure*}

Figure~\ref{fig:qualitative-comparison} shows that, although several baselines recover the main circular motif, they deviate in scale, text placement, icon appearance, and composition, whereas GroundedPPT better preserves both global structure and local details.

Second, Image-only Copy exposes a degenerate solution that visual-fidelity metrics alone cannot detect. Although it nearly reproduces the reference rendering, it recovers no native shapes or connectors and reaches 97.70\% Excess Image Coverage. GroundedPPT limits this value to 2.59\% while retaining strong visual fidelity and native-content recovery. Its performance therefore does not result from flattening the slide into a page-sized image.

\subsection{Ablation of Initial Reconstruction}
\label{sec:initial-ablation}

We ablate typed element recovery (TER) and relation modeling (RM) before render-guided refinement. Base uses a single pass of the multimodal model to recover text, native shapes, connectors, and local images, without type-specific processing or explicit inter-object relations. TER-only recovers these element types in separate passes but does not model their relations. RM-only retains the single-pass recovery of Base and subsequently infers containment, connector attachments, and layer order. TER+RM combines type-specific recovery with relation modeling.

\begin{table}[t]
\centering

\small
\renewcommand{\arraystretch}{1.08}
\setlength{\tabcolsep}{1.5pt}

\begin{tabular*}{\columnwidth}{@{\extracolsep{\fill}}lcccc@{}}
\toprule
& Base & TER-only & RM-only & TER+RM \\
\midrule

\multicolumn{5}{@{}l}{\textit{Enabled components}} \\[-2pt]

Typed element recovery
& \(\times\)
& \(\checkmark\)
& \(\times\)
& \(\checkmark\) \\

Relation modeling
& \(\times\)
& \(\times\)
& \(\checkmark\)
& \(\checkmark\) \\

\addlinespace[2pt]
\midrule
\multicolumn{5}{@{}l}{\textit{Reconstruction quality}} \\[-2pt]

LPIPS $\downarrow$
& 0.2458
& \underline{0.1711}
& 0.2441
& \textbf{0.1577} \\

Content CER $\downarrow$
& 0.0396
& \underline{0.0156}
& 0.0388
& \textbf{0.0154} \\

Layout mIoU $\uparrow$
& 0.2937
& \underline{0.3421}
& 0.3025
& \textbf{0.5085} \\

Shape F1 $\uparrow$
& 0.3980
& \underline{0.6043}
& 0.3979
& \textbf{0.6653} \\

Connector F1 $\uparrow$
& 0.3431
& 0.3584
& \underline{0.3631}
& \textbf{0.3943} \\

Excess Img. Cov. $\downarrow$
& \textbf{0.0230}
& 0.0268
& \textbf{0.0230}
& \underline{0.0259} \\

\bottomrule
\end{tabular*}

\caption{Ablation of typed element recovery (TER) and relation modeling (RM).}
\label{tab:initial-ablation}
\end{table}

Table~\ref{tab:initial-ablation} shows that typed element recovery provides the primary gains in visual fidelity, native-text recovery, and native-shape recovery. Compared with Base, TER reduces LPIPS by 30.4\% and Content CER by 60.6\%, while improving Layout mIoU, Shape F1, and Connector F1 by 4.84, 20.63, and 1.53 percentage points, respectively. These results indicate that recovering different element types separately primarily improves representation selection and native-element reconstruction. Applying relation modeling directly to Base produces only limited changes in LPIPS, Content CER, Layout mIoU, and Shape F1, although it improves Connector F1 by 2.00 percentage points. In contrast, adding relation modeling after TER further reduces LPIPS by 7.8\% and improves Layout mIoU, Shape F1, and Connector F1 by 16.64, 6.10, and 3.59 percentage points, respectively, while leaving Content CER nearly unchanged. This interaction suggests that reliable relation inference depends on accurately typed element candidates: typed recovery determines which native elements should be reconstructed, whereas relation modeling provides complementary gains by organizing their spatial and connection structure.


\subsection{Ablation of Render-Guided Refinement}
\label{sec:refinement-ablation}
We perform a cumulative ablation of Grounded Refinement. \emph{Global} allows page-wide updates; \emph{Local scope} limits each repair to the selected objects and includes directly related objects only when required; \emph{Render evidence} uses object-hidden renderings to identify which candidate objects visibly affect the diagnosed region; and \emph{Validation} verifies proposed repairs and rolls back those that fail. All variants start from the same initial PPTX and use the same pre-identified error regions. We evaluate correction quality against the reference image within these regions and unintended changes against the initial rendering outside them.

\begin{table}[t]
\centering

\small
\renewcommand{\arraystretch}{1.08}
\setlength{\tabcolsep}{1.0pt}

\begin{tabular*}{\columnwidth}{
@{\extracolsep{\fill}}lccccc@{}
}
\toprule
&
\multicolumn{1}{c}{Overall}
& \multicolumn{2}{c}{Target Region}
& \multicolumn{2}{c}{Non-target Region} \\
\cmidrule(lr){2-2}
\cmidrule(lr){3-4}
\cmidrule(lr){5-6}

Strategy
& LPIPS $\downarrow$
& LPIPS $\downarrow$
& SSIM $\uparrow$
& LPIPS $\downarrow$
& SSIM $\uparrow$ \\
\midrule

Initial
& 0.1577
& 0.0782
& 0.9129
& --
& -- \\

\midrule

Global
& \underline{0.1459}
& \textbf{0.0709}
& 0.9164
& 0.0381
& 0.9678 \\

+ Local scope
& 0.1470
& 0.0711
& 0.9163
& 0.0376
& 0.9687 \\

+ Render evidence
& 0.1467
& \underline{0.0710}
& \underline{0.9167}
& \underline{0.0358}
& \underline{0.9698} \\

+ Validation (Full)
& \textbf{0.1452}
& 0.0712
& \textbf{0.9188}
& \textbf{0.0245}
& \textbf{0.9757} \\

\bottomrule
\end{tabular*}

\caption{Ablation of render-guided refinement.}
\label{tab:refinement-ablation}
\end{table}

\paragraph{Refinement results.} Table~\ref{tab:refinement-ablation} yields three observations. First, Global achieves the lowest target LPIPS but causes the largest non-target deviation, showing that unrestricted revision may trade broader disruption for local correction. Second, object-local scope improves non-target preservation, and render evidence further reduces non-target LPIPS by 4.8\% without sacrificing target fidelity. This supports grounding repairs to objects that visibly affect the diagnosed region. Finally, Full achieves the best overall LPIPS, target SSIM, and non-target metrics. Compared with Global, it reduces non-target LPIPS by 35.7\% while maintaining comparable target LPIPS. These results show that validation and rollback convert model-proposed edits into controlled local improvements that preserve non-target content.

\section{Conclusion}

We presented GroundedPPT, a framework for reconstructing PowerPoint slides with independently addressable native elements through relation-aware reconstruction and render-guided local refinement. It recovers supported text, shapes, connectors, and necessary local images, organizes them using containment, attachment, and layer-order relations, and corrects residual discrepancies through validated object-local updates. We also introduced GroundedPPT-Bench to jointly evaluate rendered fidelity, native-content recovery, and image substitution. Experiments demonstrate improved visual fidelity and native-element recovery with limited raster use, while ablations confirm the complementary roles of typed recovery, relation modeling, and local refinement. Although GroundedPPT does not recover exact source object trees or unsupported PowerPoint features, it jointly improves rendered fidelity and native-content recovery.

\bibliography{references}

\clearpage
\end{document}